\documentclass[10pt,twocolumn,letterpaper]{article}

\usepackage[pagenumbers]{cvpr} 

\usepackage{multirow}

\definecolor{cvprblue}{rgb}{0.21,0.49,0.74}
\usepackage[pagebackref,breaklinks,colorlinks,allcolors=cvprblue]{hyperref}
\usepackage{booktabs, multirow, siunitx, graphicx}
\usepackage{booktabs, siunitx}  
\usepackage[table]{xcolor}
\usepackage{float}
\usepackage{hyperref}
\def\confName{CVPR}
\def\confYear{2027}

\title{Learning Motion Correspondence for Generative Line-Art Inbetweening}

\author{
Yinhan Zhang$^{1,*}$, \quad
Xuyi Yang$^{1,*}$, \quad
Haoran Mo$^{2}$, \quad
Yue Ma$^{1}$, \\
Zeyu Wang$^{1}$, \quad
Anyi Rao$^{1,\dagger}$ \\
\\
$^{1}$The Hong Kong University of Science and Technology \quad
$^{2}$South China University of Technology \\
\\
Project Page: \href{https://yinhan-zhang.github.io/sketchinbetween}{https://yinhan-zhang.github.io/sketchinbetween}
}

\begin{document}

\twocolumn[{%
\renewcommand\twocolumn[1][]{#1}%
\maketitle
\vspace{-3em}
\begin{center}
\centering
\includegraphics[width=\textwidth]{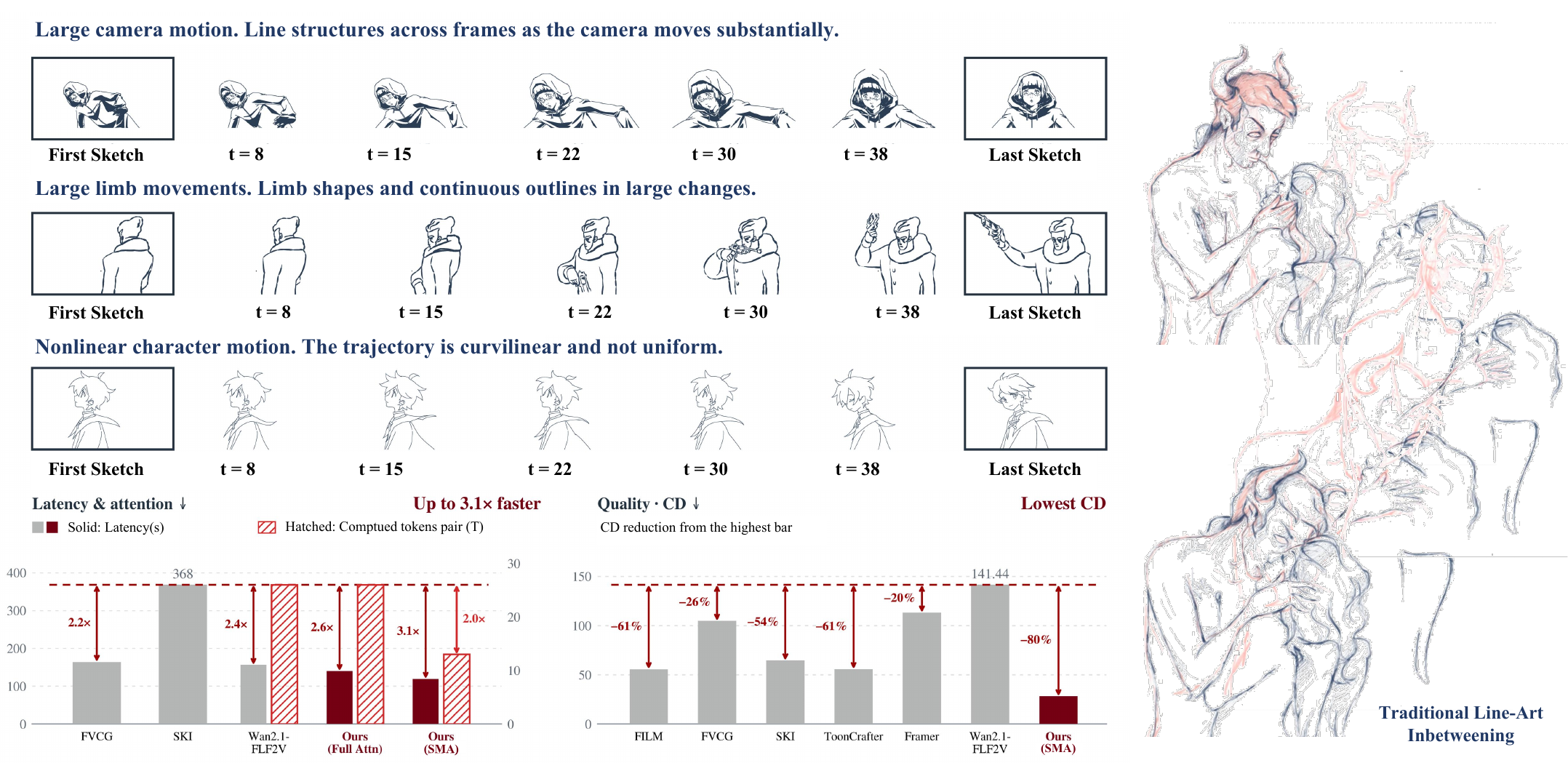}
\captionof{figure}{\textbf{Results of \emph{SketchInbetween}.}
Given the first and last line-drawing keyframes, our method generates
coherent inbetweens under large 3D motion, substantial limb movements, and nonlinear character trajectories, achieving the lowest
Chamfer Distance (CD) among the compared methods and a $3.1\times$ speedup over the baseline, while reducing attention computation by 50\% without lowering quality.
}
\label{fig:teaser}
\end{center}
}]
\maketitle

\newcommand\blfootnote[1]{%
  \begingroup
  \renewcommand\thefootnote{}\footnote{#1}%
  \addtocounter{footnote}{-1}%
  \endgroup
}

\blfootnote{$*$ Equal contribution.}
\blfootnote{$\dagger$ Corresponding author.}

\begin{abstract}
Generating intermediate frames from keyframes can reduce the manual workload of hand-drawn animation, but it requires preserving clean lines during the transition to support downstream applications. Sparse line structures make reliable endpoint correspondence challenging, and even correctly matched endpoints leave the motion trajectories. 
We present \textbf{SketchInbetween}, a generative line-art inbetweening framework that uses the video synthesis objective to train its sparse point trajectory predictor, helping preserve fine strokes and contour continuity across intermediate frames. 
An endpoint-constrained trajectory predictor separates point matching from trajectory shape, using aligned shape supervision and a shared latent variable to produce multiple plausible motions. 
To reduce the cost of dense spatiotemporal attention while retaining interactions between corresponding regions across frames, we introduce motion sparse attention, which uses the same trajectories to prioritize motion-linked block pairs within a fixed attention budget.
On our synthetic benchmark, SketchInbetween reduces Chamfer Distance by $61\%$ relative to the next-best method and achieves the highest camera consistency. It also
reduces attention calculation by 50\% without lowering the quality on the ML240 benchmark.
\end{abstract}    
\begin{figure*}[ht]
\centering
\includegraphics[width=\textwidth]{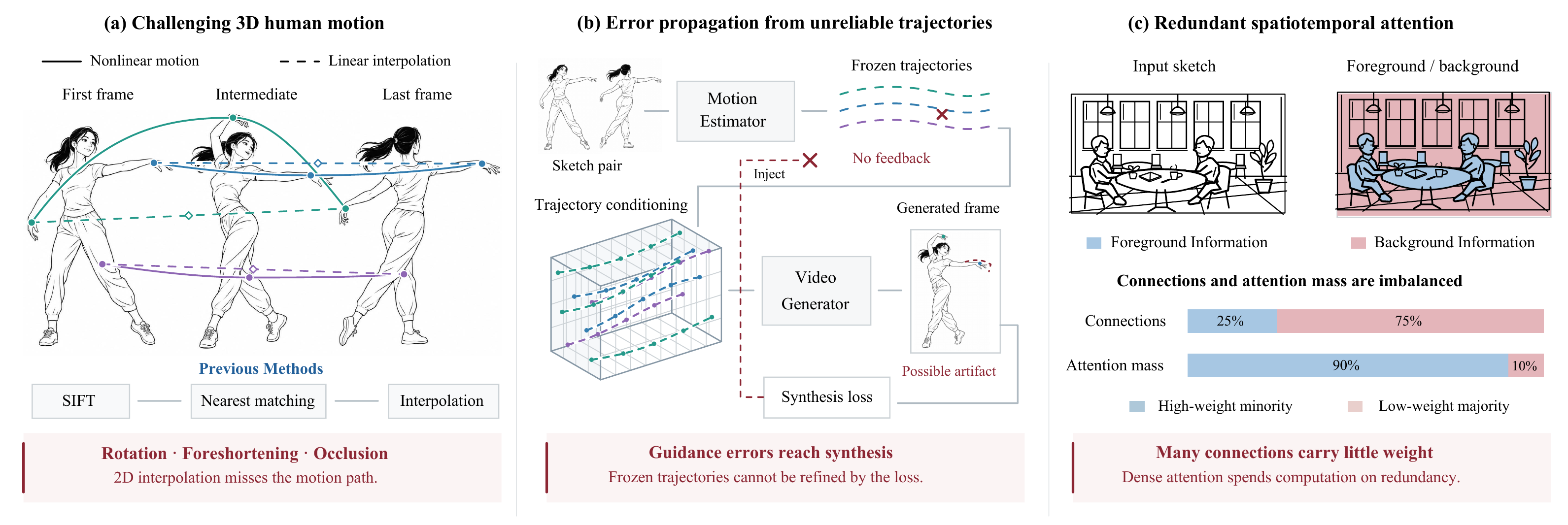}
\caption{\textbf{Motivation of our work.} (a) It is difficult to infer motion trajectories for keyframes with 3D motion, which exhibit non-planar movement between matched keypoints.
(b) With frozen trajectory guidance, the synthesis loss cannot refine the trajectories, so guidance errors can propagate into the generated frames. (c) Dense spatio-temporal attention spends most connections on repeated, low-detail background regions that carry little information, leading to attention redundancy.}
\label{fig:motivation}
\end{figure*}

\section{Introduction}
\label{sec:introduction}

In hand-drawn animation, key drawings exhibit poses and composition, while in-between drawings determine how the action unfolds. Automating this process can alleviate the tedious effort of animators, but it is particularly demanding for line art: the lines carry shape information yet occupy only a small fraction of the image. 
Appearing and disappearing strokes from occlusion and changes in topological structure during the transition bring extra challenges.
Preserving line details during the inbetweening requires maintaining their correspondence throughout motion.

Existing inbetweening methods can be broadly organized by how they construct intermediate frames.
\emph{Deformation-based approaches} estimate motion between keyframes and generate intermediate images through 2D warping~\cite{siyao2023deep,tps,kong2025linediff}.
They can retain image detail, but are sensitive to alignment errors and struggle with occlusion and 3D motion.
\emph{Geometry-based approaches} represent line structure explicitly:
AnimeInbet~\cite{siyao2023deep} matches and fuses line graphs, while LayerInbetween~\cite{mo2026layerinbetween} uses layered stroke correspondence to reason about occlusion.
\emph{Generative approaches} leverage video diffusion priors to synthesize plausible transitions beyond direct warping~\cite{xing2024tooncrafter}.
This broadens the range of intermediate generated motion and content, but keypoint conditioning alone does not specify how individual lines should move.
Framer~\cite{wang2024framer} introduces point-trajectory guidance with both interactive control and automatic refinement, demonstrating the value of explicit motion correspondence.
Nevertheless, reliable guidance remains difficult to infer from sparse line drawings: endpoint matching is uncertain, and even correct matches admit multiple intermediate motions.
These considerations motivate a shift from fitting tracked motion to learning motion useful for synthesis: we separate endpoint correspondence from intermediate motion variation and jointly train trajectory prediction with video generation.
Therefore, the synthesis objective itself refines the predicted guidance.

Despite recent progress in generative inbetweening, using motion guidance for line art synthesis presents three challenges, as illustrated in Figure~\ref{fig:motivation}:
\textbf{\emph{(1) Challenging 3D motion estimation.}}
Non-planar motion due to occlusion and 3D transformations between keyframes makes it difficult to infer the transition trajectory.
\textbf{\emph{(2) Errors propagated by unreliable trajectories.}}
Inaccurate trajectories misalign transported features, yet supervision based solely on tracked coordinates fails to provide direct feedback on how these errors affect the generated lines.
\textbf{\emph{(3) Attention redundancy.}}
Dense spatio-temporal attention computes interactions between all token pairs, ignoring motion correspondence that could restrict computation to the few regions actually linked across frames.

To address these challenges, we propose \emph{SketchInbetween}, a generative line-art inbetweening framework that predicts motion from keyframe drawings, refines generation through synthesis feedback, and reduces the cost of temporal attention:
\emph{(i) Endpoint-constrained trajectory prediction.} 
The framework predicts sparse trajectories directly from the keyframes, using an endpoint-constrained representation to separate correspondence from trajectory shape.
We combine aligned shape supervision with a shared motion latent to model variation between matched endpoints.
\emph{(ii) Joint Bidirectional Training.} 
To reduce errors from the fixed trajectory, we jointly train the trajectory predictor and frame generator using bidirectional feature transport to preserve appearance from keyframes.
Moreover, to alleviate gradient blocking from discrete feature placement, we present a straight-through estimator to refine the trajectories while filtering unreliable matches.
\emph{(iii) Motion sparse attention.} Dense spatio-temporal attention is costly, and block-level feature similarity can overlook thin lines as they transit across keyframes. We use the same trajectories to prioritize motion-linked blocks within a fixed sparse attention budget and fill the remaining slots by query-key similarity, retaining contextual interactions beyond the sampled trajectories.

Experiments on the ML240 dataset and our benchmarks for line art inbetweening show that SketchInbetween outperforms the compared methods. Although trained only on line art extracted from RGB videos and a small amount of hand-drawn data, our method generalizes well to real hand-drawn line art, including that with large 3D motion, substantial limb movements, and nonlinear character trajectories, as shown in Figure~\ref{fig:teaser}.
This indicates that the learned motion guidance fits well with different image domains.
Our contributions are summarized as follows:
\begin{itemize}
    \item We present \textbf{SketchInbetween}, a novel framework for generative line art inbetweening with a trajectory predictor that separates endpoint correspondence from stochastic intermediate motion through an endpoint-constrained representation and aligned shape supervision.

    \item We develop \textbf{Joint Bidirectional Training} to
    refine predicted trajectories using synthesis feedback. We filter
    unreliable matches, transport features from keyframes, and use straight-through gradients to pass the synthesis loss through discrete feature placement.

    \item We introduce \textbf{Sparse Motion Attention(SMA)} to reduce 50\%
    attention computation while retaining cross-frame motion
    correspondences. It prioritizes trajectory-linked blocks within
    a fixed budget and fills the remaining slots by query-key
    similarity.
\end{itemize}
\section{Related Work}
\label{sec:related_work}

\subsection{Line-art and Animation Inbetweening}
Motion-based methods synthesize intermediate frames through estimated deformations, such as segment-guided recurrent flow refinement~\cite{siyao2021deep}, keypoint-based thin-plate-spline alignment~\cite{tps, fcvg, tanveer2024motionbridge}, and generative flow estimation with warping~\cite{kong2025linediff}; while these preserve input detail, they rely on motion estimates that are difficult to recover from sparse, repetitive strokes. Geometry-based methods instead expose line structure explicitly, matching and fusing line graphs~\cite{siyao2023deep} or establishing layered stroke correspondence for occlusion handling~\cite{mo2026layerinbetween}, though their precision depends on reliable structural extraction; related directions further explore region- and stroke-level guidance~\cite{shen2024bridging}, sketch stroke synthesis~\cite{chen2023rough}, depth- and correspondence-driven line manipulation~\cite{koga2025anidepth,meng2025anidoc}, skeleton-driven bitmap character interpolation with 2.5D layer lifting~\cite{brodt2024skeleton}, vector stroke correspondence~\cite{whited2010betweenit,yang2017context}, perceptual quality assessment~\cite{chen2022improving}, and dedicated benchmarks~\cite{siyao2022animerun}. Our method uses sparse line points as correspondence anchors and avoids full stroke reconstruction: an endpoint-constrained trajectory representation separates correspondence from intermediate motion variation, while a video prior synthesizes surrounding line structures.

\subsection{Generative Inbetweening}
Video diffusion priors support synthesis beyond direct warping, e.g., adapting video diffusion to cartoon interpolation~\cite{xing2024tooncrafter}, combining forward and backward keyframe predictions~\cite{fcvg}, and bounded generation via time-reversal fusion or bidirectional sequence sampling~\cite{feng2024trf,yang2025vibidsampler}. However, endpoint conditioning alone does not explicitly specify persistent line correspondence. Framer~\cite{wang2024framer} addresses motion ambiguity through point-trajectory guidance with automatic refinement, but its control branch is trained on tracked trajectories while refinement occurs only at sampling, leaving room to optimize an endpoint-based motion predictor directly for synthesis~\cite{shi2022FiLM}; related work also conditions generation on frame-level interpolated lines~\cite{SKI}. We jointly train trajectory prediction and video generation via a straight-through surrogate for discrete feature transport, so the generator receives online motion predictions and its loss refines the intermediate path shape; we also use trajectory correspondence to allocate block-sparse attention, extending its role from motion conditioning to cross-frame computation.

\begin{figure*}[t]
\centering
\includegraphics[width=\textwidth]{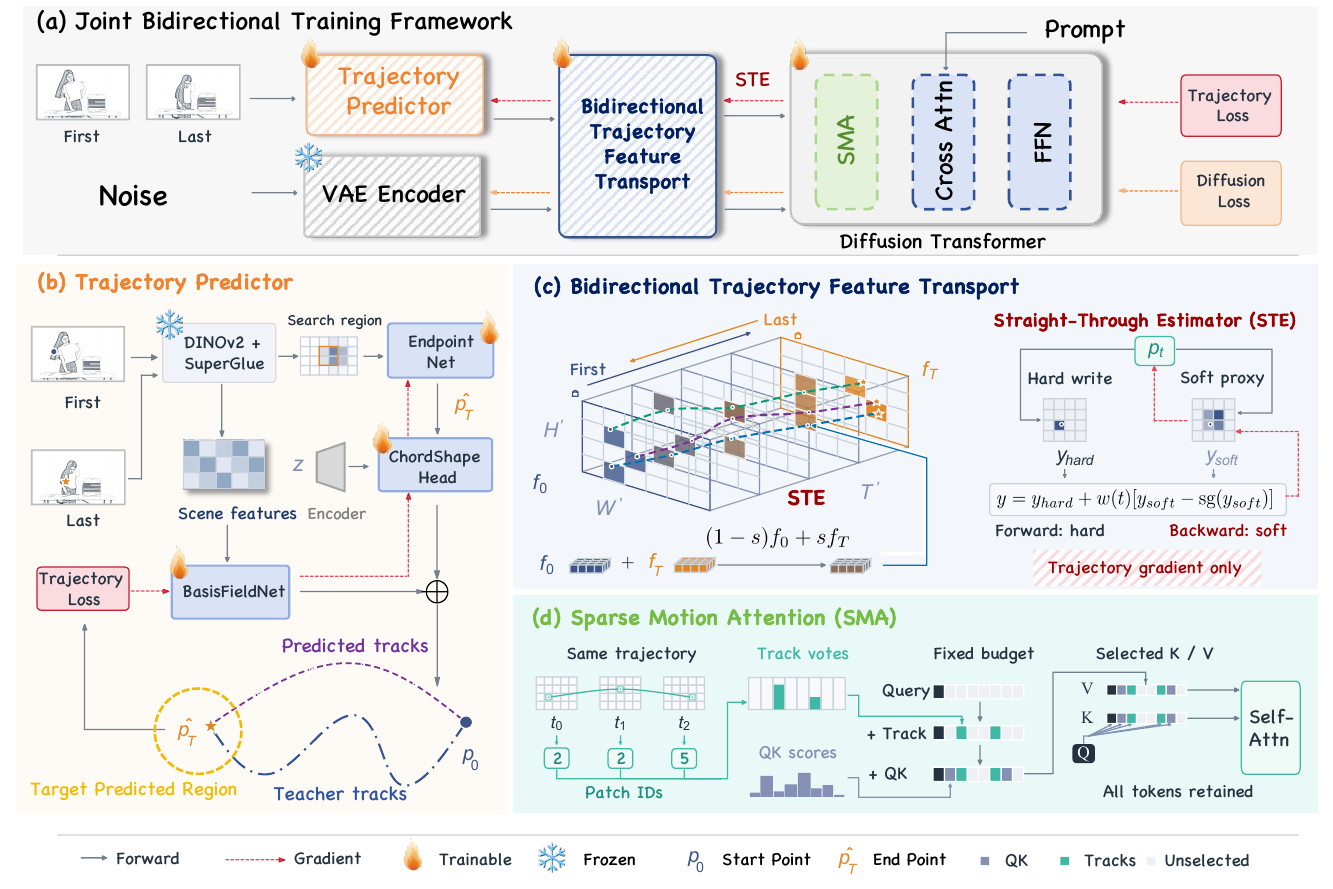}
\caption{\textbf{Overview of \emph{SketchInbetween}.} (a) The trajectory predictor and diffusion generator are jointly trained for line-art inbetweening. (b) Endpoint-constrained prediction models motion variation between matched endpoints, addressing the ambiguity of intermediate trajectories. (c) Bidirectional latent transport injects endpoint features along predicted trajectories, while a straight-through estimator enables synthesis feedback to refine motion guidance. (d) Sparse Motion Attention combines trajectory-linked connections with query--key similarity under a fixed sparse budget, reducing attention redundancy.}
\label{fig:method}
\end{figure*}

\section{Method}
\label{sec:method}


Given an initial line drawing $I_0$, a final line drawing $I_T$, and a text description $c$, line-art inbetweening aims to generate a video $X=(x_0,\ldots,x_T)$ with $x_0=I_0$ and $x_T=I_T$.
The drawings specify the endpoints, but not how the lines move between them.
As shown in Figure~\ref{fig:method}, we make this motion explicit through sparse point trajectories $\tau$, which describe the positions over time of points sampled along the lines in $I_0$.
We then generate the video conditioned on these trajectories:
\begin{equation}
\begin{aligned}
&p(X\mid I_0,I_T,c)\\
&\;=\int
\underbrace{
p_\theta(X\mid I_0,I_T,\tau,c)
}_{\text{trajectory-conditioned generation}}
\underbrace{
p_\phi(\tau\mid I_0,I_T)
}_{\text{motion prediction}}
\,\mathrm d\tau,
\end{aligned}
\label{eq:factorization}
\end{equation}
where $\phi$ and $\theta$ denote the trainable parameters of the trajectory predictor and video generator, respectively.

We first predict trajectories by separating endpoint correspondence from intermediate motion (Sec.~\ref{sec:predictor}) and then use the trajectories to select motion-relevant connections for sparse attention (Sec.~\ref{sec:attention}).
Finally, we jointly train the predictor and generator for video synthesis (Sec.~\ref{sec:joint}).

\begin{figure}[t]
    \centering
    \includegraphics[width=\linewidth]{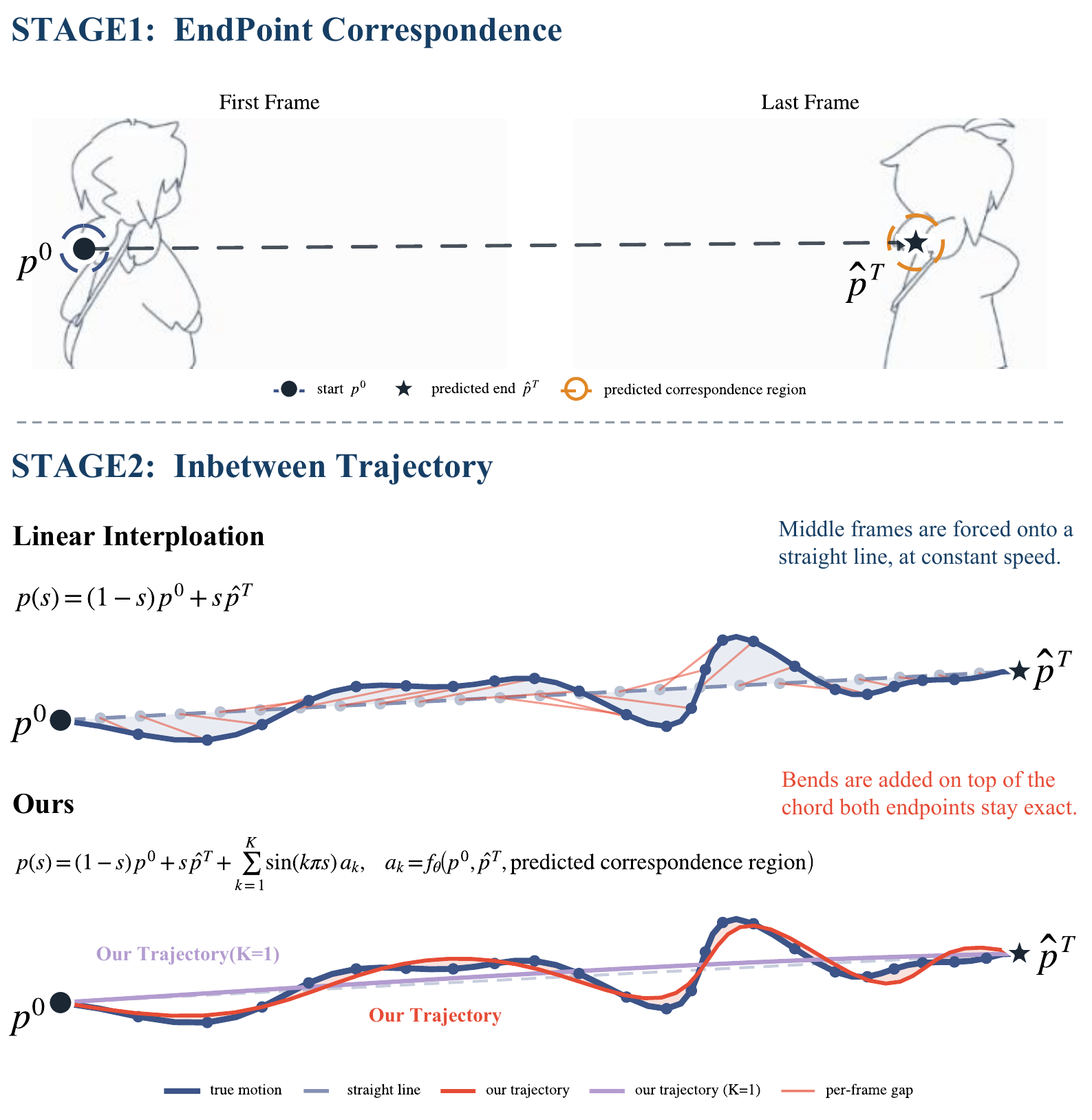}
    \caption{\textbf{Overview of our trajectory predictor.} Linear endpoint interpolation forces a straight, constant-speed path, while we propose two complementary priors that resolve the endpoint and motion ambiguities. \textbf{(i) Stage 1:} high-confidence vision correspondences give region-level endpoints, avoiding brittle exact point matching; \textbf{(ii) Stage 2:} a smooth, differentiable sine-basis function fits the curved residual on the endpoint chord, keeps both endpoints exact since the bases vanish at the boundaries, and captures finer variation with more bases.
    }
    \label{fig:traj_predictor}
\end{figure}

\subsection{Trajectory Predictor}
\label{sec:predictor}

Training a motion predictor from only two drawings is ill-posed in two ways: endpoint correspondences are ambiguous, and the motion between matched endpoints admits multiple valid solutions. We derive supervision from teacher tracks extracted by running Co-Tracker~\cite{karaev2025cotracker3} on the source sketch video. However, directly regressing these point-wise tracks from endpoint drawings yields almost no predictive power ($R^2\!\approx\!0$ in our experiments), indicating that exact intermediate positions are fundamentally underdetermined by endpoint observations alone.

This observation motivates our design. Rather than directly regressing point correspondences, we retain only high-confidence matches identified through DINOv2~\cite{oquab2023dinov2} region similarity and SuperGlue~\cite{sarlin2020superglue} matching evidence. We supervise endpoint correspondences at the region level, considering a prediction correct if it falls within a tolerance region centered at the target centroid.

Given these correspondences, we decouple local trajectory geometry from global motion coordination. Specifically, an endpoint-preserving representation models the local motion shape of each point while strictly maintaining its endpoint constraints. Meanwhile, a shared global motion latent, sampled from a VAE posterior over motion, captures dependencies among points and coordinates their individual trajectories into a coherent motion pattern. This decomposition allows individual trajectories to remain geometrically grounded while preserving the collective structure of the motion.
We introduce the trajectory representation first and the training objective second. Throughout, correspondence is determined by endpoint evidence, local motion shape is learned from aligned teacher tracks, and global coordination is captured by the shared latent, preventing any single component from having to resolve all sources of ambiguity.

Concretely, for $N$ query points $\{p_i^0\}_{i=1}^{N}$ sampled on the first drawing, region matching restricts each endpoint to a plausible part of the final drawing; combining DINOv2 similarities with region-level SuperGlue votes yields candidate regions that may merge several sources, and a learned confidence $c_i^{\mathrm{match}}$ keeps only reliable matches for supervision.
Given the predicted endpoint $\hat p_i^T$, we write each path as a direct connection plus a learned residual,
\begin{equation}
\begin{aligned}
p_i(s)
={}&(1-s)\,p_i^0+s\,\hat p_i^T\\
&+\sum_{k=1}^{K}\sin(k\pi s)\,a_{i,k},
\end{aligned}
\quad s=t/T\in[0,1].
\label{eq:trajectory}
\end{equation}
where the coefficients $a_{i,k}\in\mathbb R^2$ depend on drawing features and endpoint geometry.
Because the sine bases vanish at $s=0$ and $s=1$, every path joins $p_i^0$ to $\hat p_i^T$ whatever its coefficients: learning a curved motion cannot displace the region-level endpoint, and evaluating the path at any $s$ avoids the drift of integrating stepwise velocities.

Between fixed endpoints, a point may still move early or late, or on either side of the direct connection; a deterministic predictor would average such alternatives toward a straight path.
We therefore condition the residual on a video-level latent $z\in\mathbb R^8$, sampled from a VAE posterior over motion and shared by all points, so a single draw provides coherent motion while each point responds through its own features.
An encoder $q_\phi(z\mid\beta^\star)$ infers this posterior from a descriptor of the teacher tracks during training; at inference only the two drawings are observed, so $z$ is drawn from a Gaussian fitted to the aggregate posterior.

Supervision respects the same decoupling: since a region-level endpoint may differ from its tracked counterpart, we align each teacher track to $\hat p_i^T$ by adding $s\,(\hat p_i^T-p_i^\star(1))$, so prediction and target share endpoints and their difference measures shape alone.
Detaching shape gradients from the correspondence branch, we train with a Smooth-$L_1$ loss on aligned residuals, and a KL regularizer on the variational posterior.

\subsection{Sparse Motion Attention}
\label{sec:attention}

Dense spatiotemporal attention incurs substantial computation and
memory costs in line-art generation, where many token pairs involve
blank background regions. Yet ranking blocks by pooled feature
similarity can miss cross-frame correspondences between thin strokes.
We introduce \emph{Sparse Motion Attention}, which uses
predicted point trajectories to link blocks visited by the same point
across frames. SMA prioritizes these connections within a fixed
attention budget and fills the remaining slots by feature similarity.

\paragraph{Motion correspondence in attention.} We flatten the video grid into $L$ tokens and group consecutive tokens into $M=\lceil L/B\rceil$ blocks of size $B=64$. We map each valid
trajectory sample to the token grid using the same coordinate and
visibility processing as in feature transport. Let $b_i(t)$ denote
the block visited by trajectory $i$ at token time $t$, and let
$\mathcal V_i$ contain its valid times. Each pair of valid samples
at different times casts a vote for the corresponding query--key
block pair:
\begin{equation}
C_{ab}
=
\sum_i \sum_{\substack{t,t'\in\mathcal V_i\\t\ne t'}}
\mathbf{1}\!\left[b_i(t)=a,\ b_i(t')=b\right].
\label{eq:trajectory_votes}
\end{equation}
For each query block $a$, we retain exactly $k=\lceil rM\rceil$ key
blocks, where $r$ is the retention ratio. We first keep $a$ itself,
then form $\mathcal G_a$ by taking up to
$P=\min(k-1,\lceil\eta k\rceil)$ other blocks with the highest
positive votes. Here, $\eta$ controls the share of the budget
available for motion-supported connections. We fill the remaining
slots by ranking the unselected blocks with
$S_{ab}=\bar{\mathbf q}_a^\top\bar{\mathbf k}_b/\sqrt d$,
where the bars denote block means and $d$ is the head dimension.
If $\mathcal S_a$ is the resulting set of key blocks, the attention
output for query token $n$ is
\begin{equation}
\begin{aligned}
\mathbf o_n
&=
\sum_{m\in\mathcal I_n}
\frac{\exp(\mathbf q_n^\top\mathbf k_m/\sqrt d)}
     {\sum_{\ell\in\mathcal I_n}
      \exp(\mathbf q_n^\top\mathbf k_\ell/\sqrt d)}
\mathbf v_m, \\[3pt]
\mathcal I_n
&=
\left\{m:\left\lfloor m/B\right\rfloor
\in\mathcal S_{\lfloor n/B\rfloor}\right\}.
\end{aligned}
\label{eq:motion_selected_attention}
\end{equation}
The block means determine which keys are available. The individual
token features determine how much weight each selected key receives.

\paragraph{Attention Efficiency.} The same trajectories that guide endpoint feature transport also preserve cross-frame attention connections, while feature-based selection
covers regions outside the tracked paths. A block-sparse kernel
evaluates only the selected tiles and returns an output for every
query token. Per head, pooled block scoring costs
$\mathcal O(M^2d)$, and attention over the selected tiles costs
$\mathcal O(LkBd)$, compared with $\mathcal O(L^2d)$ for dense
attention. At a $50\%$ block retention ratio, SMA evaluates roughly
half as many token pairs as dense attention, before accounting for
routing overhead. We assess the resulting speedup and its effect on
generation quality by comparing dense and sparse inference under
the same evaluation settings.

\subsection{Joint Bidirectional Training}
\label{sec:joint}

A point trajectory tells the generator where a stroke moves, but the
stroke's appearance can also change between the two input drawings.
Transporting only the initial features can therefore create a mismatch
near the final frame. We instead blend features from both drawings along
each predicted path. This makes the path responsible for where the
blended features are placed, yet tracking supervision alone cannot
determine whether those placements support line-art synthesis. We
therefore train the predictor and generator jointly, using a
straight-through estimator (STE) to pass synthesis feedback through
the discrete feature placement.

We encode the endpoint drawings separately with the VAE to obtain
$f_0$ and $f_T$. For trajectory $i$ at intermediate latent frame $j$,
let $\xi_i(j)$ be its position and let $F_z$ be the number of latent
frames. For each retained sample, we write
\begin{equation}
\begin{aligned}
Y[j,\lfloor\xi_i(j)\rfloor]
&= (1-\alpha_{ij})f_0[\xi_i(0)]
   + \alpha_{ij}f_T[\xi_i(F_z-1)], \\[3pt]
\alpha_{ij}
&= \frac{j}{F_z-1}\chi_i.
\end{aligned}
\label{eq:feature_transport}
\end{equation}
where $f[\xi]$ denotes spatial feature sampling and $\chi_i$ indicates
whether the final observation is reliable. If it is invalid, the
retained samples use only the initial feature. The blended feature
specifies what is written, and $\xi_i(j)$ specifies where it is written.
We concatenate $Y$ with the known-endpoint mask to form $y_{\mathrm{hard}}$.
Because moving a point within the same grid cell leaves its hard write
unchanged, we construct a soft condition $y_{\mathrm{soft}}$ from the
same samples using bilinear sampling and writing. A small coordinate
change then varies the weights assigned to the four neighboring cells.
At flow-matching time $u$, we use
\begin{equation}
y_u =
y_{\mathrm{hard}}
+
\mathbf{1}[u > u_{\min}]
\bigl(
y_{\mathrm{soft}}
-
\operatorname{sg}(y_{\mathrm{soft}})
\bigr).
\label{eq:straight_through}
\end{equation}
where $\operatorname{sg}$ denotes stop-gradient. The forward condition equals $y_{\mathrm{hard}}$ at every step. During the high-noise interval $u>u_{\min}$, gradients follow the soft writes to the intermediate path coordinates. Endpoint coordinates are detached. SMA uses the same retained trajectory samples during joint training, with its discrete block selection outside the coordinate gradient path.

After predictor pretraining and generator warm-up, we train jointly
with tracked trajectories, online predictions, and samples without
trajectory guidance. Tracked trajectories provide reliable guidance,
online predictions expose the generator to deployment conditions,
and dropping trajectories supports generation when guidance is absent.
For online predictions, we sample the video-level latent $z$ from
$p_{\mathrm{dep}}$ to construct the generator condition. Samples from
the teacher-conditioned posterior are used for trajectory supervision.
Let $Z=\mathcal E(X)$ be the target video latent,
$\epsilon\sim\mathcal N(0,I)$, and $Z_u=(1-u)Z+u\epsilon$. We optimize
\begin{equation}
\mathcal L_{\mathrm{joint}}
=
\mathbb E\!\left[
\left\|V_\theta(Z_u,u,c,y_u)-(\epsilon-Z)\right\|_{\mathcal U}^{2}
\right]
+\lambda_{\mathrm{traj}}\mathcal L_{\mathrm{traj}}(\phi),
\label{eq:joint_objective}
\end{equation}
where the expectation includes the trajectory source, latent sampling
for online predictions, flow time, and noise. Here, $c$ denotes the
remaining conditions, and $\|\cdot\|_{\mathcal U}^{2}$ averages squared
error over the unknown latent entries, excluding the observed endpoint
groups. We update the generator's LoRA parameters $\theta$ and the
predictor parameters $\phi$. Trajectory supervision anchors the
predictions to tracked motion, while the flow-matching loss adjusts
online paths according to how their feature placements affect
line-art synthesis.
\section{Experiment}

\subsection{Implementation Details}

\paragraph{Experimental Setup and Datasets.}
We evaluate SketchInbetween on the MixamoLine240 (ML240) dataset~\cite{siyao2021deep} and a synthetic benchmark that we construct by combining sequences from the Anita dataset~\cite{Anita2024} and selected RGB-extracted videos. On ML240, we follow the AnimeInbet midpoint interpolation protocol~\cite{siyao2022animerun}. We evaluate at the native resolution of $720 \times 720$ and report results on the 100 test sequences of ML240.
We build our generator on Wan-2.1-14B~\cite{wan2025wan} and adapt it to use trajectory-guided block-sparse attention, retaining 50\% of the key blocks for each query block. We use a learning rate of $10^{-5}$ and optimize a flow-matching loss together with a distillation loss from the dense-attention teacher, with a weight of $0.5$ on the distillation term.

\paragraph{Evaluation Metrics.}
We report PSNR, SSIM, and LPIPS to assess pixel-level fidelity, structural similarity, and perceptual similarity to the reference drawings, respectively. We also report Chamfer distance (CD)~\cite{siyao2021deep} and DISTS~\cite{dists} to measure the spatial discrepancy between predicted and reference strokes. For each video, we use VBench-I2V~\cite{huang2024vbench} to evaluate consistency.

\begin{figure*}[t]
\centering
\includegraphics[width=\textwidth]{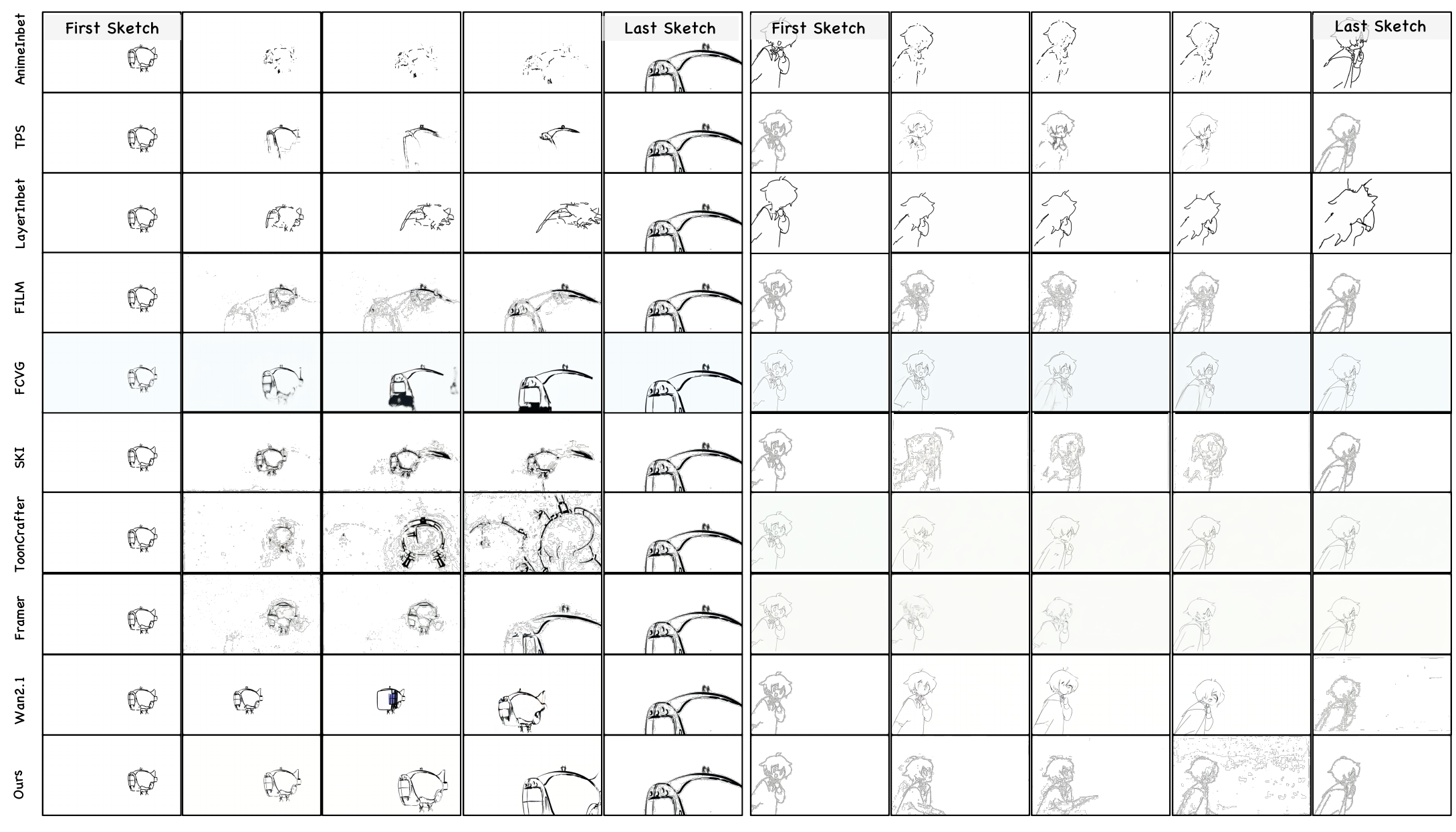}
\caption{\textbf{Comparisons with baseline methods.}
SketchInbetween produces smooth transitions while preserving object contours and fine line details.
In particular, it significantly improves frame interpolation under large 3D motion and maintains consistency in nonlinear transformation.
}

\label{fig:qualitative_comparison}
\end{figure*}

\subsection{Quantitative Comparisons}

Table~\ref{tab:quantitative} compares SketchInbetween with
graphics-based line-art methods and learned video methods on ML240
and the Synthetic Benchmark.
On ML240, SketchInbetween matches the best reported SSIM ($0.86$)
and DISTS ($0.15$) at the displayed precision. The graphics-based
methods obtain lower Chamfer distances, with AnimeInbet achieving
$23.87$ compared with $46.13$ for SketchInbetween. This reflects
more precise stroke placement in the reference midpoint
reconstruction. SketchInbetween achieves stronger cross-frame
subject consistency, scoring $97.88$, or $2.83$ points above
LayerInbetween, the strongest graphics-based baseline on this
metric. On the Synthetic Benchmark, SketchInbetween outperforms
all three graphics-based methods across the seven reported metrics.
The largest difference is in stroke alignment, where it achieves
a CD of $21.73$ compared with $212.64$ for TPS-Inbetween, the
best graphics-based result.
On ML240, SketchInbetween achieves lower CD than ToonCrafter,
Framer, and Wan2.1-FLF2V, with FILM and FCVG retaining an
advantage on this metric. SketchInbetween leads the group on all
three VBench-I2V metrics, with the largest margin in subject
consistency ($97.88$ versus $96.84$ for FCVG). On the Synthetic
Benchmark, its advantage extends to all three frame-level
metrics. SketchInbetween reduces CD by $60.99\%$ relative to FILM,
the next-best method ($21.73$ versus $55.70$), and achieves the
highest SSIM ($0.85$) and lowest DISTS ($0.12$). These results
show that the gains in stroke placement are accompanied by
closer structural and perceptual agreement with the reference
drawings. SketchInbetween also achieves the best performance across all four VBench-I2V metrics on this benchmark, with subject consistency reaching $94.17$, compared with $93.84$ for the strongest baseline, LayerInbetween.

\begin{table*}[t]
    \centering
    \caption{Quantitative comparisons on two datasets.
    CD is scaled by $10^5$.
    Cam-Cons denotes camera consistency.
    }
    \label{tab:quantitative}
    \scriptsize
    \setlength{\tabcolsep}{2.5pt}
    \renewcommand{\arraystretch}{1.15}
    \resizebox{\linewidth}{!}{%
    \begin{tabular}{@{} l *{2}{
        S[table-format=1.3, mode=text, reset-text-series=false]
        S[table-format=3.2, mode=text, reset-text-series=false]
        S[table-format=1.2, mode=text, reset-text-series=false]
        S[table-format=2.2, mode=text, reset-text-series=false]
        S[table-format=2.2, mode=text, reset-text-series=false]
        S[table-format=2.2, mode=text, reset-text-series=false]
    }
    S[table-format=2.2, mode=text, reset-text-series=false] @{}}
        \toprule
        \multirow{3}{*}{Method}
          & \multicolumn{6}{c}{ML240}
          & \multicolumn{7}{c}{Synthetic Benchmark} \\
        \cmidrule(lr){2-7}\cmidrule(lr){8-14}
          & \multicolumn{3}{c}{}
          & \multicolumn{3}{c}{VBench-I2V}
          & \multicolumn{3}{c}{}
          & \multicolumn{4}{c}{VBench-I2V} \\
        \cmidrule(lr){5-7}\cmidrule(lr){11-14}
          & {SSIM$\uparrow$} & {CD$\downarrow$} & {DISTS$\downarrow$}
          & {I2V$\uparrow$} & {Subj-Cons$\uparrow$} & {Aes-Qual$\uparrow$}
          & {SSIM$\uparrow$} & {CD$\downarrow$} & {DISTS$\downarrow$}
          & {I2V$\uparrow$} & {Subj-Cons$\uparrow$} & {Aes-Qual$\uparrow$}
          & {Cam-Cons$\uparrow$} \\
        \midrule
        \multicolumn{14}{@{}l}{\textit{Traditional methods}} \\
        AnimeInbet~\cite{siyao2023deep}
          & 0.86 & \bfseries 23.87 & 0.19
          & 93.46 & 93.16 & 38.89
          & 0.84 & 237.31 & 0.32
          & 86.67 & 92.22 & 33.83 & 43.70 \\
        TPS-Inbetween~\cite{tps}
          & 0.86 & 25.25 & 0.15
          & 97.41 & 94.98 & 41.54
          & 0.84 & 212.64 & 0.23
          & 95.25 & 86.84 & 41.19 & 54.12 \\
        LayerInbetween~\cite{mo2026layerinbetween}
          & 0.85 & 34.80 & 0.17
          & 96.98 & 95.05 & 39.96
          & 0.83 & 245.27 & 0.30
          & 90.59 & 93.84 & 36.73 & 49.40 \\
        \midrule
        \multicolumn{14}{@{}l}{\textit{Generative methods}} \\
        FILM~\cite{reda2022film}
          & 0.86 & 35.80 & 0.17
          & 95.93 & 94.57 & 44.40
          & 0.83 & 55.70 & 0.14
          & 95.63 & 93.78 & 45.62 & 42.78 \\
        SKI~\cite{SKI}
          & 0.84 & 49.29 & 0.17
          & 93.98 & 94.08 & 44.22
          & 0.83 & 64.53 & 0.16
          & 95.11 & 92.15 & 44.70 & 57.53 \\
        FCVG~\cite{fcvg}
          & 0.85 & 38.26 & 0.15
          & 97.91 & 96.84 & 47.66
          & 0.83 & 104.83 & 0.15
          & 97.28 & 93.60 & 46.14 & 50.90 \\
        ToonCrafter~\cite{xing2024tooncrafter}
          & 0.84 & 85.48 & 0.18
          & 96.08 & 94.56 & 48.06
          & 0.82 & 55.75 & 0.17
          & 94.60 & 90.69 & 44.83 & 49.80 \\
        Framer~\cite{wang2024framer}
          & 0.84 & 115.29 & 0.19
          & 94.88 & 95.11 & 44.47
          & 0.82 & 113.21 & 0.17
          & 93.88 & 92.24 & 44.73 & 46.79 \\
        Wan2.1-FLF2V~\cite{wan2025wan}
          & 0.82 & 211.77 & 0.21
          & 91.32 & 91.51 & 46.48
          & 0.79 & 141.44 & 0.19
          & 94.00 & 88.61 & 47.38 & 56.02 \\
        \textbf{Ours}
          & \bfseries 0.86 & 46.13 & \bfseries 0.15
          & \bfseries 98.07 & \bfseries 97.88 & \bfseries 48.40
          & \bfseries 0.85 & \bfseries 21.73 & \bfseries 0.12
          & \bfseries 97.37 & \bfseries 94.17 & \bfseries 47.45
          & \bfseries 59.94 \\
        \bottomrule
    \end{tabular}%
    }
\end{table*}


\subsection{Qualitative Results}

Figure~\ref{fig:qualitative_comparison} compares intermediate frames
generated from the same input keyframes for two challenging transitions.
In the left example, a small object expands to fill much of the frame. AnimeInbet produces fragmented outlines, and TPS-Inbetween retains parts of the upper contour while losing portions of the front and lower contours. FILM produces faint, overlapping outlines at intermediate scales. SketchInbetween progressively enlarges the object while preserving its rounded body and the divisions of the front window. These details remain aligned with the body as its camera changes across frames.
In the right example, the character turns toward a side profile, changing both the head silhouette and the visible facial features.
AnimeInbet leaves gaps along the head and shoulder contours, while LayerInbetween preserves the outer silhouette but drops much of the
facial detail. SketchInbetween renders a gradual head turn and keeps the hair outline, facial features, and shoulder contour recognizable across the displayed frames. Spurious background strokes appear in a late intermediate frame.
Across both cases, SketchInbetween produces coherent transitions that preserve the spatial relationships between fine strokes and the larger structures they define.

\subsection{Ablation Study}

\begin{figure}[t]
    \centering
    \includegraphics[width=\linewidth]{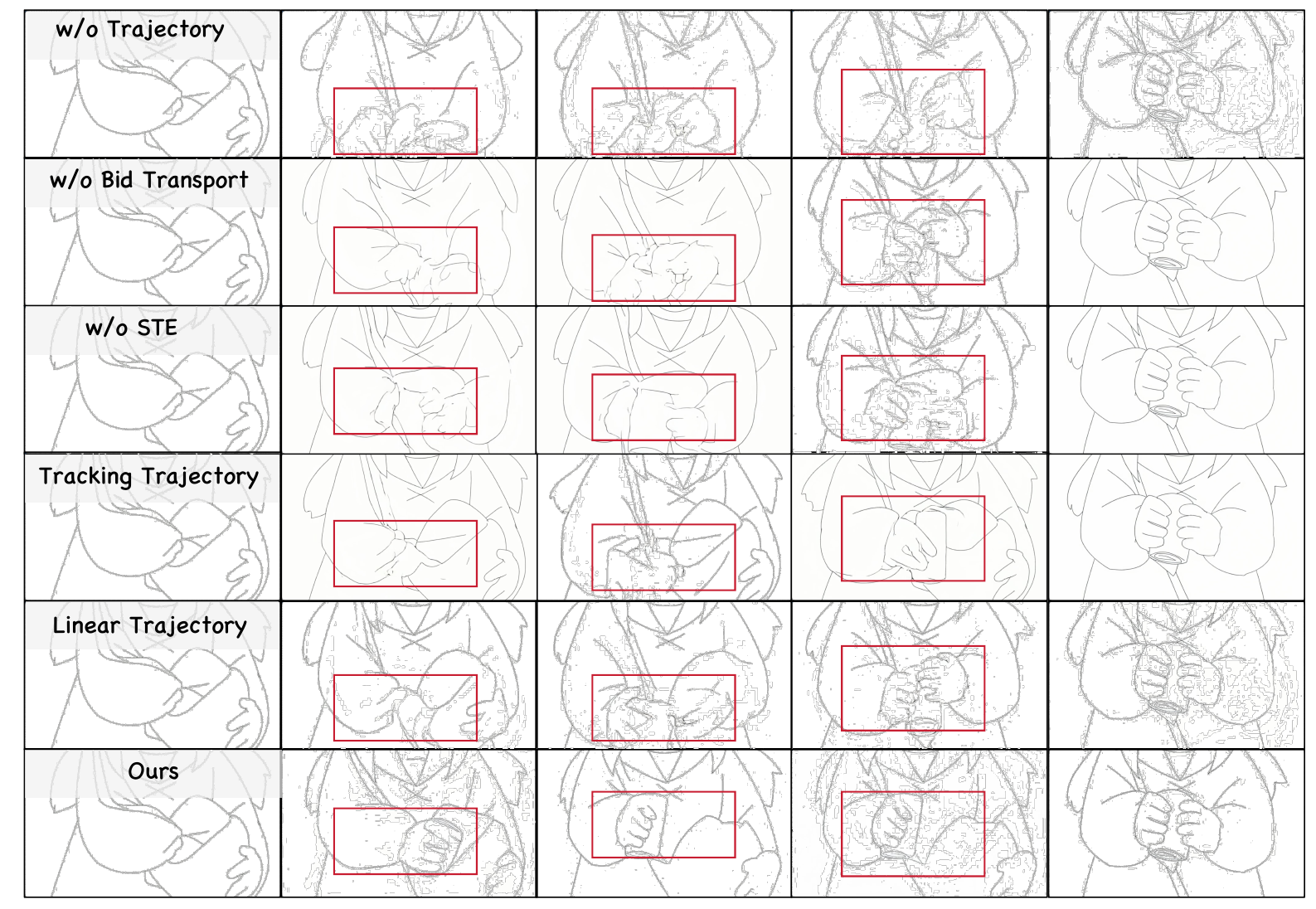}
    \caption{\textbf{Ablation results.}
    Compared with linear trajectory guidance, our
    predicted trajectory better captures how the character changes grip
    while turning the object upright.}
    \label{fig:ablation}
\end{figure}

We evaluate our components on the Synthetic Benchmark in Table~\ref{tab:trajectory_ablation}.
With the generator checkpoint and sampling settings fixed, we compare
generation without trajectories, with trajectories extracted from the
complete reference video, and with trajectories predicted from the
endpoint drawings. Predicted trajectories reduce CD by $59.42\%$
relative to generation without guidance ($21.73$ versus $53.55$)
and improve subject consistency from $92.79$ to $94.17$. Tracking trajectories achieve the best PSNR ($19.02$) and LPIPS ($0.15$), while the full model achieves the best stroke alignment (CD of $21.73$). Notably, the SMA variant obtains the highest subject consistency score of $95.37$, while the full model achieves $94.17$. 
In Figure~\ref{fig:ablation}, linear interpolation guides
each point along a straight path at constant speed. The full model
shows a clearer change in grip as the character turns the object
upright.
Removing bidirectional transport increases CD from $21.73$ to
$50.34$, showing the benefit of using features from both endpoint
drawings for stroke alignment. Removing STE reduces SSIM from
$0.85$ to $0.71$ and PSNR from $18.79$ to $14.56$, highlighting
the role of synthesis feedback in preserving structural fidelity.
For our sparse motion attention, there is no significant difference from full attention after training, but we have reduced the attention computation by half.

\begin{table}[t]
    \centering
    \caption{Ablation study on the Synthetic Benchmark. CD values are multiplied by $10^5$.
    VBench-I2V scores follow the project evaluation implementation and are multiplied by $100$.}
    \label{tab:trajectory_ablation}
    \small
    \setlength{\tabcolsep}{4pt}
    \renewcommand{\arraystretch}{1.1}
    \resizebox{\linewidth}{!}{%
    \begin{tabular}{
        l
        S[table-format=2.2, mode=text, reset-text-series=false]
        S[table-format=1.3, mode=text, reset-text-series=false]
        S[table-format=2.2, mode=text, reset-text-series=false]
        S[table-format=2.2, mode=text, reset-text-series=false]
        S[table-format=2.2, mode=text, reset-text-series=false]
        S[table-format=2.2, mode=text, reset-text-series=false]
        S[table-format=2.2, mode=text, reset-text-series=false]
        S[table-format=2.2, mode=text, reset-text-series=false]
    }
        \toprule
        \multirow{2}{*}{\textbf{Variant}}
          & \multicolumn{4}{c}{}
          & \multicolumn{4}{c}{VBench-I2V$\uparrow$} \\
        \cmidrule(lr){6-9}
          & {PSNR$\uparrow$} & {SSIM$\uparrow$}
          & {LPIPS$\downarrow$} & {CD$\downarrow$}
          & {I2V$\uparrow$} & {Subj-Cons$\uparrow$}
          & {Mot-Smo$\uparrow$} & {Cam-Cons$\uparrow$} \\
        \midrule
        w/o Trajectory
          & 18.69 & 0.82 & 0.17 & 53.55
          & 96.44 & 92.79 & 98.72 & 52.61 \\
        w/o Bidirectional Transport
          & 18.69 & 0.82 & 0.16 & 50.34
          & 96.57 & 93.22 & 98.71 & 50.90 \\
        w/o STE
          & 14.56 & 0.71 & 0.26 & 43.35
          & 96.61 & 93.39 & 96.50 & 47.44 \\
        \midrule
        Ours (Tracking trajectory)
          & \bfseries 19.02 & 0.83 & \bfseries 0.15 & 43.68
          & 96.20 & 92.76 & 98.65 & 59.14 \\
        Ours (SMA)
          & 18.75 & 0.83 & 0.16 & 28.22
          & 97.32 & \bfseries 95.37 & 98.71 & 53.70 \\
        \textbf{Ours (Full model)}
          & 18.79 & \bfseries 0.85 & 0.16 & \bfseries 21.73
          & \bfseries 97.37 & 94.17 & \bfseries 98.72 & \bfseries 59.94 \\
        \bottomrule
    \end{tabular}%
    }
\end{table}

\section{User Study}
\label{sec:user_study}

\paragraph{Study design.}
We conducted a double-blind user study to evaluate the perceptual
quality of generated line-art animations, collecting 66 sets of user
ratings across 10 comparison groups.
The study included ten methods, comprising the dense- and
sparse-attention variants of SketchInbetween and eight baselines.
Within each comparison group, all methods received the same input
keyframes.
Every evaluated animation was generated by its corresponding method,
and no ground-truth intermediate animation was available for these
keyframe pairs.
The study therefore assessed how well each result preserved the input
drawings and produced a coherent transition between them.

All results were anonymized and presented in randomized order.
Participants rated the animations without access to method names,
and method identities were concealed during score collection and
initial aggregation.
Each result received a separate score for each of five criteria
on a five-point scale, with higher scores indicating better quality.
Participants were instructed to consider the complete animation
and use the input keyframes as references when evaluating line
structure, motion, and semantic consistency.

\begin{figure*}[t]
    \centering
    \includegraphics[width=\textwidth]{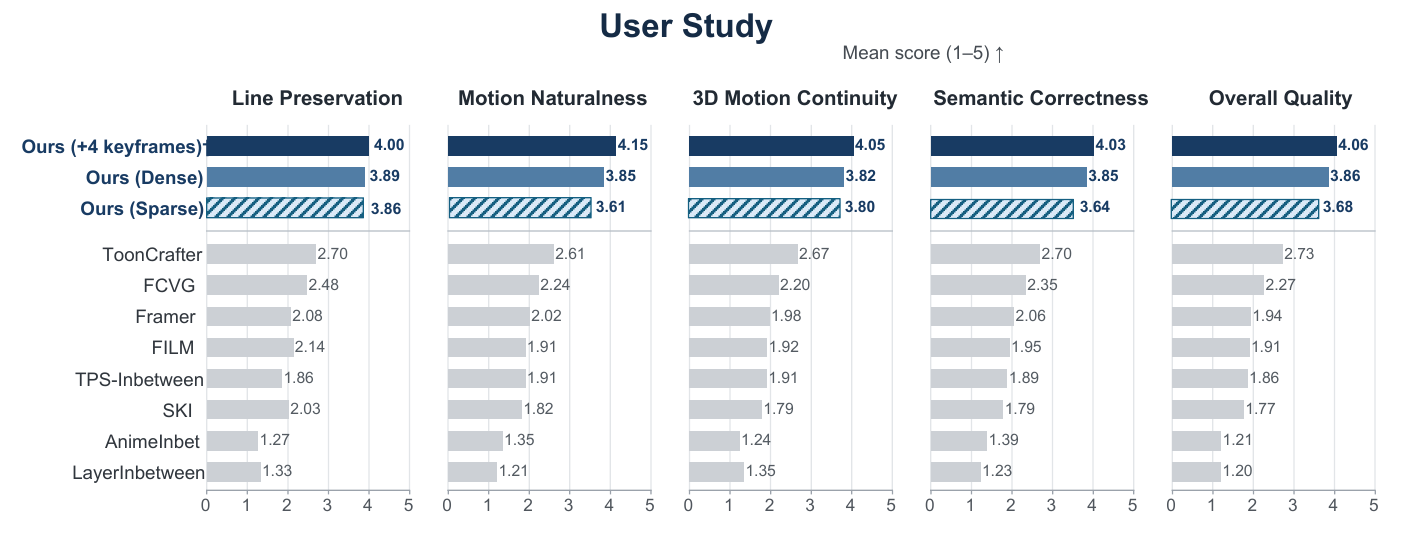}
    \caption{\textbf{User study results.}
    Mean ratings on a five-point scale, with higher scores indicating
    better perceived quality.
    Both the dense- and sparse-attention variants of SketchInbetween
    receive higher mean ratings than all baselines across the five
    criteria.
    Providing four additional intermediate keyframes yields the
    highest mean ratings.
    Blue bars denote our configurations, gray bars denote baselines,
    and hatching identifies the sparse-attention variant.}
    \label{fig:user_study}
\end{figure*}

\paragraph{Evaluation criteria.}
We provided the following definitions to distinguish the five
aspects of perceptual quality.

\begin{enumerate}
    \item \textbf{Line preservation.}
    The extent to which the animation preserves clear, continuous
    outlines and fine strokes consistent with the input drawings.
    Participants inspected unexplained line fading, broken contours,
    duplicated edges, and spurious strokes.
    Changes caused by plausible occlusion or disocclusion were
    considered part of the motion.

    \item \textbf{Motion naturalness.}
    The plausibility of the movement of characters, limbs, and
    carried objects between the endpoint poses.
    Participants considered motion paths, articulation, and timing,
    including acceleration, deceleration, pauses, and changes in
    direction.
    Sudden jumps, implausible shortcuts, sliding, unexplained freezes,
    and abrupt bursts reduced the score.
    The assessment also considered whether the animation expressed
    the movement implied by the keyframes.

    \item \textbf{3D motion continuity.}
    The coherence of perspective, foreshortening, apparent size,
    and occlusion relationships during changes in pose or viewpoint.
    Participants inspected whether rotations and movements in depth
    unfolded continuously while preserving recognizable object
    structure.
    Stable framing was considered appropriate when the keyframes
    implied no camera movement, and changes in apparent size were
    assessed together with perspective and depth cues.

    \item \textbf{Semantic correctness.}
    The consistency of subject identity, body structure, object
    identity, and interactions throughout the animation.
    Participants checked whether characters and objects remained
    recognizable and whether actions were compatible with the
    endpoint drawings.
    Examples of errors included implausible changes in body parts,
    transformations between unrelated objects, and inconsistent
    contact between a hand and a carried object.

    \item \textbf{Overall quality.}
    The overall perceptual quality of the animation, considering
    line preservation, motion naturalness, 3D continuity, semantic
    correctness, and distracting visual artifacts.
    Participants gave a holistic judgment of how convincingly the
    animation connected the two input drawings.
\end{enumerate}

\paragraph{Scoring and aggregation.}
For each criterion, scores of 1 through 5 corresponded to very poor,
poor, fair, good, and excellent quality, respectively.
Participants applied these criteria consistently across the
anonymized results.
We report the mean collected score for each method and criterion
in Table~\ref{tab:user_study}.
These scores measure perceptual agreement with the input drawings
and the plausibility of the generated transition, without requiring
a ground-truth intermediate sequence.

\begin{table*}[t]
\centering
\caption{\textbf{User study results.}
Mean ratings on a five-point scale, with higher scores indicating
better perceived quality.
The study collected 66 sets of user ratings across 10 comparison
groups, with all generated results anonymized and presented in
randomized order.
Bold indicates the highest score in each column.}
\label{tab:user_study}
\footnotesize
\setlength{\tabcolsep}{7pt}
\renewcommand{\arraystretch}{1.15}
\begin{tabular}{lccccc}
\toprule
Method
& \shortstack{Line\\Preservation $\uparrow$}
& \shortstack{Motion\\Naturalness $\uparrow$}
& \shortstack{3D Motion\\Continuity $\uparrow$}
& \shortstack{Semantic\\Correctness $\uparrow$}
& \shortstack{Overall\\Quality $\uparrow$} \\
\midrule
Ours (+4 Intermediate Keyframes)
& \textbf{4.00}
& \textbf{4.15}
& \textbf{4.05}
& \textbf{4.03}
& \textbf{4.06} \\
Ours (Dense, two keyframes)
& 3.89
& 3.85
& 3.82
& 3.85
& 3.86 \\
Ours (Sparse, two keyframes)
& 3.86 & 3.61 & 3.80 & 3.64 & 3.68 \\
\midrule
ToonCrafter
& 2.70 & 2.61 & 2.67 & 2.70 & 2.73 \\
FCVG
& 2.48 & 2.24 & 2.20 & 2.35 & 2.27 \\
Framer
& 2.08 & 2.02 & 1.98 & 2.06 & 1.94 \\
FILM
& 2.14 & 1.91 & 1.92 & 1.95 & 1.91 \\
TPS-Inbetween
& 1.86 & 1.91 & 1.91 & 1.89 & 1.86 \\
SKI
& 2.03 & 1.82 & 1.79 & 1.79 & 1.77 \\
AnimeInbet
& 1.27 & 1.35 & 1.24 & 1.39 & 1.21 \\
LayerInbetween
& 1.33 & 1.21 & 1.35 & 1.23 & 1.20 \\
\bottomrule
\end{tabular}
\end{table*}

\paragraph{Results and analysis.}
Both variants of SketchInbetween receive higher mean ratings than
all baselines across the five criteria.
ToonCrafter is the strongest baseline in every category, with an
overall quality score of 2.73.
SketchInbetween achieves overall scores of 3.86 with dense attention
and 3.68 with sparse attention, exceeding ToonCrafter by 1.13 and
0.95 points, respectively.
The dense variant also improves line preservation from 2.70 to 3.89
and motion naturalness from 2.61 to 3.85.
Its higher ratings for 3D motion continuity and semantic correctness
indicate that the perceived improvement extends to coherent
structural changes and consistent subject--object relationships.

The dense and sparse variants receive similar mean scores for line
preservation (3.89 versus 3.86) and 3D motion continuity
(3.82 versus 3.80).
Larger differences occur in motion naturalness (3.85 versus 3.61)
and semantic correctness (3.85 versus 3.64), accompanied by a
0.18-point difference in overall quality.
These ratings suggest that sparse attention largely retains the
perceived line fidelity and 3D continuity of the dense variant,
while motion and semantic consistency remain more sensitive to
the reduced attention budget.

\paragraph{Statistical analysis.}
We performed two-sided paired comparisons at the rating-session
level and applied Holm correction across 135 comparisons.
The analysis included 11 sessions.
We additionally estimated pointwise 95\% confidence intervals
for the mean differences by resampling rating sessions.

All three configurations of SketchInbetween received higher
session-level mean ratings than all eight baselines across
the five criteria.
For overall quality, the dense and sparse variants exceeded
ToonCrafter by 1.110 and 0.813 points, respectively, with pointwise
95\% confidence intervals of [0.781, 1.429] and [0.523, 1.083].
However, none of the 135 comparisons reached statistical
significance after Holm correction, with the smallest adjusted
$p$-value being 0.132.

A sensitivity analysis restricted to seven sessions with valid
ratings for all eight examples retained positive mean differences
between each SketchInbetween configuration and every baseline
across all five criteria.
These results show a consistent direction of the observed rating
advantage, while the available session-level evidence remains
insufficient to establish significance under the full
multiple-comparison correction.

\begin{figure*}[t]
    \centering
    \includegraphics[width=\textwidth]{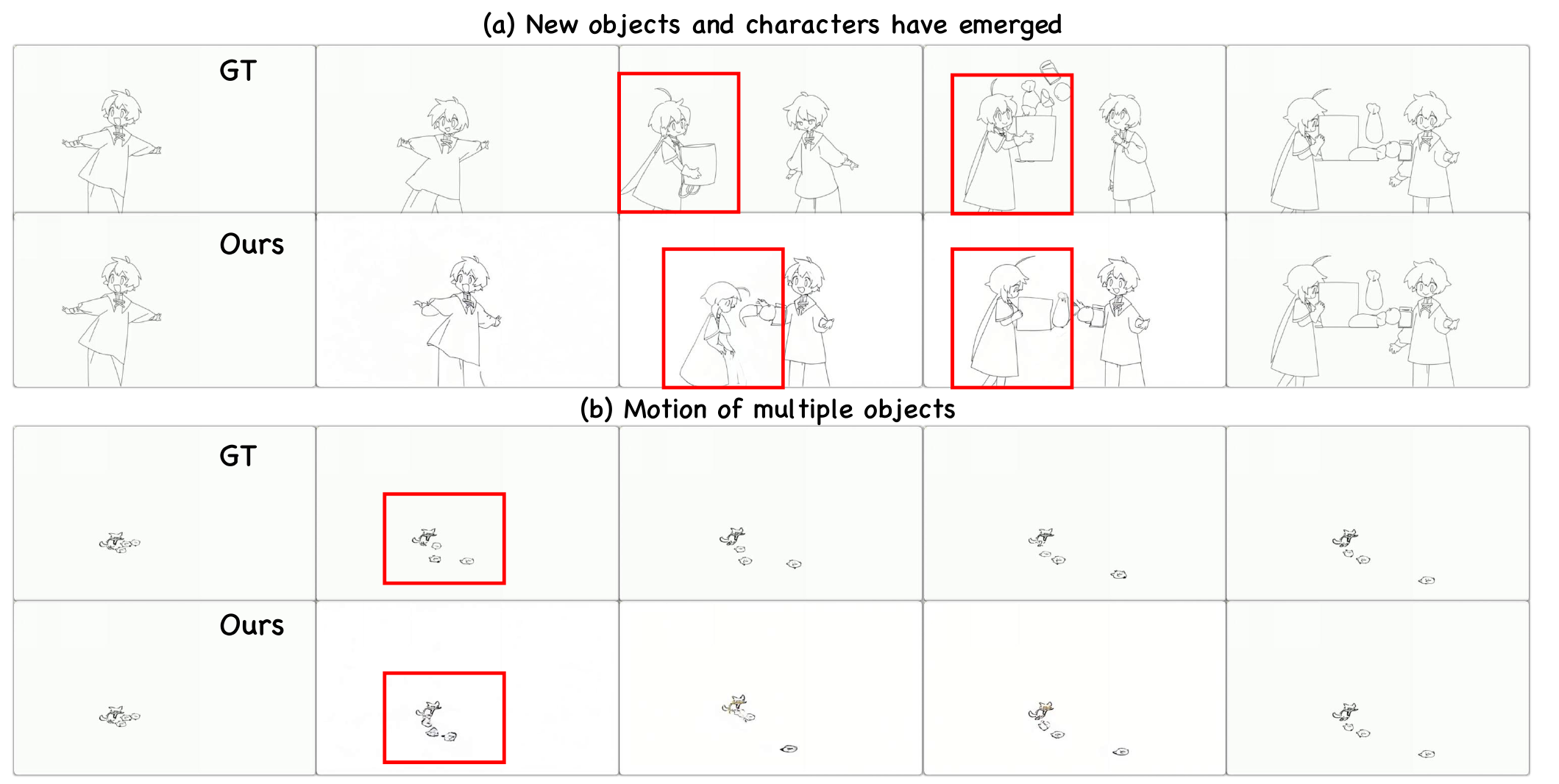}
    \caption{\textbf{Hard cases in generative line-art inbetweening.}
    Ground-truth and generated sequences are shown in the upper
    and lower rows of each example, respectively.
    (a) The emergence of a new character and additional objects
    introduces ambiguity in intermediate poses, object placement,
    and event timing.
    (b) Multiple objects moving apart exhibit overlapping contours
    and deviations in their relative spacing.
    Red boxes highlight representative discrepancies.}
    \label{fig:hard_case}
\end{figure*}

\section{Hard Case Analysis}
\label{sec:hard_case}

We examine two challenging scenarios in which endpoint drawings
leave intermediate events and object interactions underconstrained.
Figure~\ref{fig:hard_case} compares generated frames with the
corresponding ground-truth sequences.
These examples reveal difficulties in determining how previously
unseen content enters the scene and how closely spaced objects
separate along different motion paths.

\paragraph{Emergence of new characters and objects.}
Figure~\ref{fig:hard_case}(a) shows a substantial change in scene
composition between the input drawings.
The first frame contains a single character, whereas the last frame
includes a second character and several additional objects.
Generating the transition requires determining when the new
character becomes visible, how that character enters the scene,
and how the associated objects appear and interact.
The endpoint drawings constrain the final arrangement but provide
limited evidence about the ordering and timing of these events.

SketchInbetween generates the additional character and objects,
but their intermediate development differs from the reference.
In the third displayed frame, the reference shows the entering
character holding a container with a clearly defined body pose.
Our result depicts a smaller, forward-leaning figure with
incomplete lower-body contours, while nearby object shapes appear
in a different arrangement.
In the following frame, the generated character and container
become more recognizable, but the placement of the surrounding
objects and their relationships to the characters still differ
from the reference.
The model therefore recovers the broad change in scene composition
while exhibiting errors in intermediate anatomy, object placement,
and action progression.
This case illustrates the ambiguity of content emergence.
A newly visible subject has limited correspondence and appearance
evidence in the first drawing, leaving the generator to infer
much of its intermediate structure and interaction with the scene.

\paragraph{Coordinated motion of multiple objects.}
Figure~\ref{fig:hard_case}(b) presents several small objects that
begin in a compact arrangement and subsequently move apart.
This setting requires maintaining separate object identities
while coordinating their relative positions over time.
Because the objects occupy few pixels and have similar local
contours, small correspondence or placement errors can substantially
affect their apparent separation and shape.

The generated sequence captures the broad dispersal of the group,
including an object moving farther toward the lower right.
However, the highlighted early intermediate frame contains
elongated and overlapping strokes around the closely spaced
objects, whereas the reference preserves more clearly separated
outlines.
Their relative spacing also differs in the subsequent frame,
indicating that individual objects do not follow the same temporal
progression as the reference.
These artifacts suggest that sparse motion guidance can capture
the overall displacement while leaving local separation and
interactions insufficiently constrained.
Feature placement near neighboring trajectories is a potential
source of such ambiguity, although the displayed frames alone
do not isolate its contribution.

\paragraph{Implications.}
The two cases expose complementary limitations of endpoint-guided
line-art synthesis.
Content emergence requires reasoning about visibility, intermediate
structure, and event timing, while multiple-object motion requires
preserving distinct contours and coordinating several interacting
paths.
Additional intermediate keyframes could constrain the progression
of newly appearing content, and explicit visibility or object-level
correspondence modeling may help maintain separation during
multi-object motion.
These examples motivate improving the representation of
intermediate events and object interactions alongside trajectory
accuracy.

\section{Conclusion}
We propose SketchInbetween, a novel framework that predicts sparse trajectories from the first and last line drawings and uses them to guide stroke-preserving synthesis and reduce inference cost through Sparse Motion Attention.


{
    \small
    \bibliographystyle{ieeenat_fullname}
    \bibliography{main}
}

\end{document}